%% file: AAAI2027_Paper.tex
\documentclass[letterpaper]{article} % DO NOT CHANGE THIS
\usepackage{aaai2027}  % DO NOT CHANGE THIS
\usepackage[hyphens]{url}  % DO NOT CHANGE THIS
\usepackage{graphicx} % DO NOT CHANGE THIS
\usepackage{natbib}  % DO NOT CHANGE THIS AND DO NOT ADD ANY OPTIONS TO IT
\usepackage{caption} % DO NOT CHANGE THIS AND DO NOT ADD ANY OPTIONS TO IT
\usepackage{algorithm}
\usepackage{algorithmic}
\usepackage{amsmath,amssymb}
\usepackage{array}
\usepackage{multirow}

\usepackage{newfloat}
\usepackage{listings}
\DeclareCaptionStyle{ruled}{labelfont=normalfont,labelsep=colon,strut=off} % DO NOT CHANGE THIS
\floatstyle{ruled}
\newfloat{listing}{tb}{lst}{}
\floatname{listing}{Listing}

\usepackage{booktabs}

\title{UADT: Uplift-Aware Decision Transformer for Budget-Constrained Sequential Marketing Incentive Allocation}

\author{
    Zixing Shi\textsuperscript{\rm 1}
    \equalcontrib,
    Yilei Zhao\textsuperscript{\rm 1}\equalcontrib,
    Hua Wei\textsuperscript{\rm 1}\equalcontrib,
    Shijiao Yu\textsuperscript{\rm 1},
    Peng Li\textsuperscript{\rm 1},
    Tianzhu Wei\textsuperscript{\rm 1},
    Junjun Zhang\textsuperscript{\rm 1}\corresponding
}

\affiliations{
    \textsuperscript{\rm 1}DiDi Chuxing, Beijing, China\\
    shizeesing@gmail.com, cathyzhao@didiglobal.com
}

\begin{document}

\maketitle

\begin{abstract}
Budget-constrained marketing incentive allocation on financial platforms requires repeated decisions under limited resources while accurately distinguishing users' inherent value from intervention-induced incremental gains. Existing causal marketing methods typically treat each marketing opportunity independently and cannot capture the long-term effects of historical interactions. Sequence-based methods often rely on observed returns as policy-learning signals, which may conflate inherent value with intervention-induced gains. To address these limitations, we propose an innovative framework, \textit{Uplift-Aware Decision Transformer (UADT)}, which is designed for budget-constrained sequential marketing incentive allocation. UADT first constructs a Sequential Causal Uplift model to estimate action-specific potential revenues and historical action propensities. It then computes incremental revenues relative to no intervention and accumulates them into uplift-to-go as a long-term incremental-value conditioning signal. UADT employs Decision Transformer as the policy backbone and uses multiple training objectives to learn an uplift-aware sequential policy from observational logs subject to selection bias while balancing long-term incremental value against intervention costs. UADT further introduces long-term value guidance to improve multi-round decision quality. During inference, budget-constrained policy search selects a high-revenue policy satisfying the given budget. Experiments on public, synthetic, and real-world industrial datasets demonstrate that UADT achieves higher average revenue than state-of-the-art baselines across different budget levels.
\end{abstract}

\section{Introduction}
Financial platforms commonly offer incentives (e.g., coupons and instant discounts) to promote credit-based payment services \cite{lopez2020cost,yu2021joint}. Unlike one-shot campaigns, users interact with the platform repeatedly, and their responses to current incentives may depend on prior interventions and behaviors \cite{cao2019dynamic,liu2023dynamic}. Meanwhile, incentive allocation is constrained by an overall budget \cite{albert2022commerce}. Therefore, the platform must determine when and how to intervene by jointly considering users' historical interactions, long-term incremental value, and budget consumption. This makes budget-constrained incentive allocation an inherently sequential decision problem \cite{zhang2021bcorle,castiglioni2022unifying}.

Existing causal marketing methods, including uplift modeling \cite{kunzel2019metalearners,du2019improve} and decision-focused causal approaches \cite{zhou2023direct,zhang2026bi}, estimate heterogeneous incremental effects to distinguish intervention-induced gains from users' inherent value, thereby supporting personalized incentive allocation. However, most of these methods operate in a single-round setting by treating each marketing opportunity independently, without explicitly modeling historical interventions, temporal response patterns, or the long-term effects of current actions. Therefore, they are not well suited to multi-round sequential marketing incentive allocation.

Recent sequence modeling methods have been developed to capture sequential user interactions. Decision Transformer (DT) formulates policy learning as return-conditioned sequence prediction \cite{chen2021decision}, while SACO further applies this paradigm to budget-constrained coupon allocation \cite{kong2026saco}. However, these methods typically rely on observed returns as the policy-learning signal. Such returns conflate users' inherent value with intervention-induced gains \cite{gutierrez2017causal,kallus2019classifying,nagalapatti2024pairnet}. Consequently, a high-return trajectory may simply involve a user with high inherent value, even when the assigned incentives yield limited incremental gains. This mismatch between observed returns and incremental value may cause sequential policies to favor users with high inherent value rather than high-uplift users.

In real-world marketing scenarios, continuously conducting large-scale randomized trials is often costly, and training data are therefore commonly collected from observational logs generated by existing marketing policies~\cite{swaminathan2015counterfactual,kallus2018removing,zhou2025two}. Since historical policies assign incentives selectively, the resulting data are subject to selection bias~\cite{xiao2024addressing,rosenbaum1983central,kallus2018confounding}. An effective sequential marketing incentive allocation method should not only capture long-term dependencies and use incremental value as the policy-learning signal, but also correct selection bias in observational data.

To address these challenges, we propose the \textit{Uplift-Aware Decision Transformer (UADT)}, an innovative sequential decision framework for budget-constrained multi-round marketing incentive allocation. Specifically, we develop a Sequential Causal Uplift (SCU) model that captures users' historical interactions to estimate action-specific potential revenues and historical action propensities. Based on these estimates, we construct uplift-to-go (UTG) by accumulating estimated incremental revenues relative to no intervention. Unlike conventional return-to-go (RTG) in DT, UTG captures the long-term incremental value induced by marketing actions rather than users' inherent value. To learn reliable policies from observational logs, UADT adopts DT as the sequential policy backbone and combines doubly robust uplift optimization with cost-aware policy learning to mitigate selection bias from historical incentive allocation and balance incremental value against intervention cost across different budget levels. In addition, we design a pretrained and frozen UTG critic model to capture the conditional mean and uncertainty of long-term incremental value, providing long-horizon guidance for policy learning and reducing sensitivity to noisy or fortuitously high UTG targets. During inference, a budget-constrained policy inference procedure further selects a high-revenue policy that satisfies the given budget.
\textbf{Our major contributions are summarized as follows:}
\begin{itemize}
    \item We propose UADT, the first uplift-driven Decision Transformer framework for budget-constrained multi-round marketing incentive allocation, establishing a new paradigm for sequential causal policy learning.
    
    \item We introduce uplift-to-go as a long-term incremental-value conditioning signal to replace observed return conditioning, disentangling intervention-induced gains from users' inherent value and aligning sequential policy learning with the long-term effects of marketing actions.
    
    \item We develop a multi-objective uplift-aware sequential policy learning mechanism for decision action prediction, enabling reliable multi-round decisions from observational logs subject to selection bias while accounting for the long-term effects and costs of interventions.
    
    \item We conduct extensive experiments on public, synthetic, and industrial datasets. The results demonstrate that UADT achieves higher average revenue than state-of-the-art baselines under each evaluated budget level.
\end{itemize}

\section{Related Work}

\subsection{Uplift Modeling for Marketing}
Uplift modeling aims to estimate the heterogeneous treatment effects of marketing interventions on user outcomes \cite{oprescu2024estimating,zhu2025rethinking,balazadeh2026causalpfn}. Meta-learners reduce treatment-effect estimation to supervised learning problems using different modeling strategies (e.g., S-, T-, and X-learners \cite{kunzel2019metalearners}, and DR-learners \cite{kennedy2023towards}). Tree-based methods recursively partition the feature space to capture treatment-effect heterogeneity (e.g., Uplift Tree \cite{radcliffe2011real} and Causal Forest \cite{wager2018estimation}). Deep counterfactual models learn latent representations and estimate potential outcomes under different actions (e.g., TARNet and CFRNet \cite{shalit2017estimating}, and DragonNet \cite{shi2019adapting}). 
Recent decision-focused causal methods, including DFCL \cite{zhou2024decision} and Bi-DFCL \cite{zhang2026bi}, further incorporate downstream intervention allocation and budget objectives into model training. 
However, these methods mostly operate in a single-round setting and struggle to capture temporal dependencies induced by historical interventions and the long-term effects of current actions.

\subsection{Sequential Decision Making for Marketing}
Sequential decision-making methods have been applied to multi-round marketing interactions to optimize long-term outcomes under budget or resource constraints \cite{cai2023marketing,lin2023safe,cheng2026learning}. Reinforcement learning methods formulate sequential marketing as Markov Decision Processes (MDPs)~\cite{puterman2014markov} to model long-term user responses through state transitions, while constrained variants such as CMDPs~\cite{xiao2019model} optimize cumulative rewards under explicit constraints. More recently, Transformer-based offline reinforcement learning methods have leveraged historical interaction trajectories to capture long-range dependencies. DT autoregressively predicts actions from historical trajectories conditioned on target returns~\cite{chen2021decision}. Building on this sequence-modeling paradigm, SACO incorporates budget constraints into coupon allocation~\cite{kong2026saco}. Despite modeling historical interactions, these methods remain driven by observed returns and do not explicitly distinguish users' inherent value from intervention-induced gains.

\begin{figure*}[t]
    \centering
    \includegraphics[width=\textwidth]{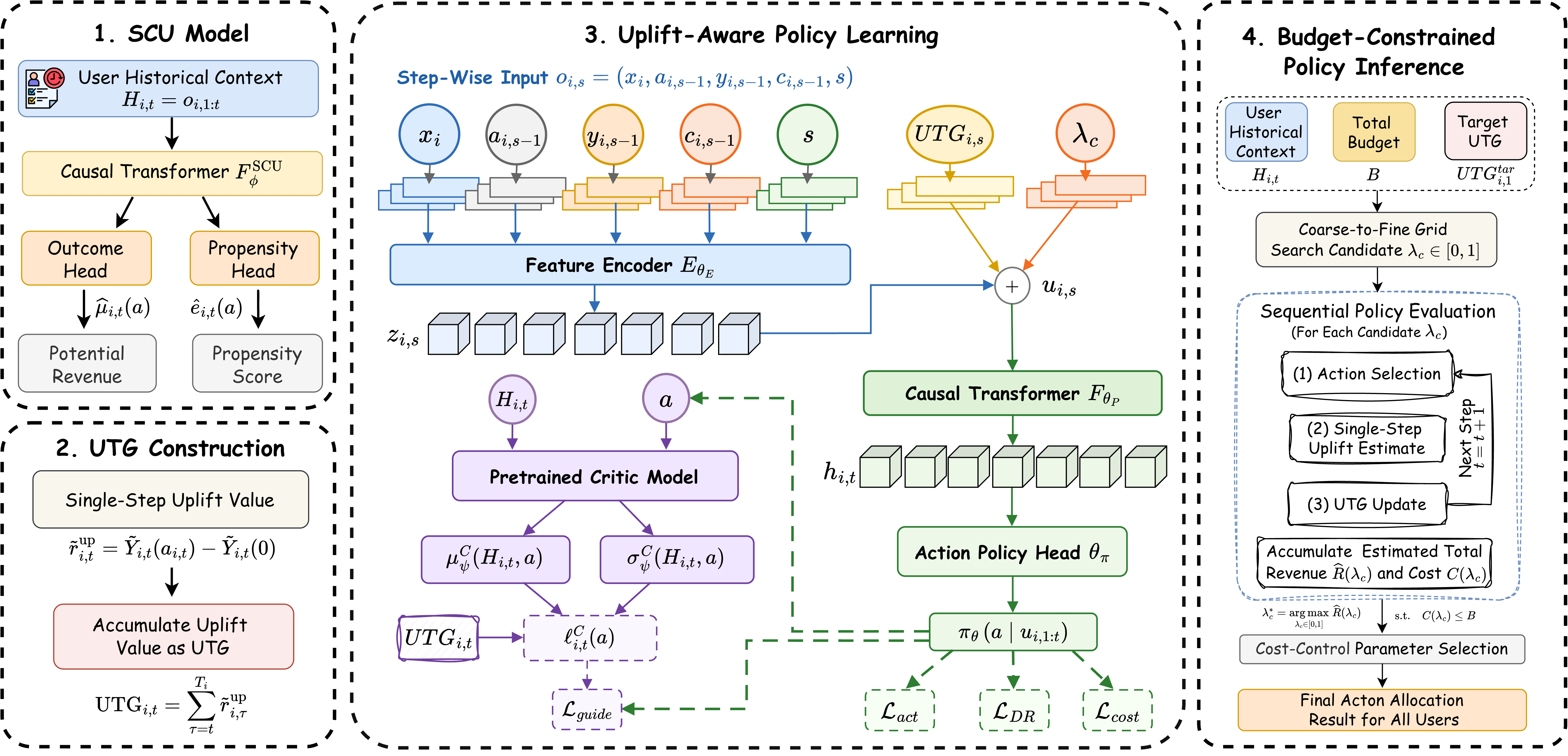}
    \caption{The framework of UADT: (1) Estimate action-specific potential revenues and historical action propensities from user interactions; (2) Construct UTG from estimated incremental revenues; (3) Learn an uplift-aware sequential policy for decision action prediction using multiple training objectives; (4) Perform sequential policy inference under budget constraints.}
    \label{fig:uadt_framework}
\end{figure*}

\section{Problem Formulation}

We study budget-constrained sequential incentive allocation in financial marketing platforms. Let \(\mathcal{U}=\{1,\ldots,N\}\) denote the set of users, and let \(\mathcal{A}=\{0,1,\ldots,K\}\) denote the discrete action space. For each user \(i\), the platform observes an interaction trajectory containing \(T_i\) decision steps.
Before selecting an action at decision step \(t\), the platform receives the step-wise input \(o_{i,t}=(x_i,a_{i,t-1},y_{i,t-1},c_{i,t-1},t)\), where \(x_i\) denotes the static user features, and \(a_{i,t-1}\), \(y_{i,t-1}\), and \(c_{i,t-1}\) denote the incentive action, observed revenue, and incurred cost at the previous decision step, respectively. The variable \(t\) denotes the current decision position.

The pre-decision history available at step \(t\) is defined as \(H_{i,t}\triangleq o_{i,1:t}\), where \(o_{i,1:t}=(o_{i,1},\ldots,o_{i,t})\). Here, \(H_{i,t}\) denotes the user historical context, comprising the user features and all available historical incentive, revenue, and cost information before the current decision. Given \(H_{i,t}\), the historical marketing policy selects a factual action \(a_{i,t}\in\mathcal{A}\), where \(a_{i,t}=0\) denotes no intervention, and the remaining actions correspond to different types or intensities of marketing incentives. After the action is applied, the platform observes the revenue \(y_{i,t}\) and cost \(c_{i,t}\).

The training data consist of observational user trajectories generated by historical marketing policies. We denote the observational data as \(\mathcal{D}_{\mathrm{OBS}}=\{(x_i,(a_{i,t},y_{i,t},c_{i,t})_{1\leq t\leq T_i}):i\in\mathcal{U}\}\).
Let \(Y_{i,t}(a)\) denote the potential revenue of user \(i\) at decision step \(t\) under action \(a\), given the pre-decision history \(H_{i,t}\). Since each observational trajectory records only the action assigned by the historical policy, only the factual outcome is observed, i.e., \(y_{i,t}=Y_{i,t}(a_{i,t})\), while the potential revenues under the remaining actions are unobserved.

The cost of each incentive action is predetermined by the platform. We define the cost of action \(a\) as \(C(a)=\kappa_a\), where \(\kappa_0=0\) indicates that the no-intervention action incurs no incentive cost. Accordingly, the factual cost recorded in the observational trajectory is \(c_{i,t}=C(a_{i,t})\).

Given an overall budget \(B\), the objective is to learn a sequential policy \(\pi\) that allocates marketing incentives across users and decision steps. Let \(a_{i,t}^{\pi}\) denote the action selected by policy \(\pi\) for user \(i\) at decision step \(t\). The platform aims to maximize cumulative revenue while keeping the total incentive cost within the budget:
\begin{equation}
\begin{aligned}
\max_{\pi}
\quad &
\sum_{i=1}^{N}
\sum_{t=1}^{T_i}
Y_{i,t}
\left(
a_{i,t}^{\pi}
\right)
\\
\mathrm{s.t.}
\quad &
\sum_{i=1}^{N}
\sum_{t=1}^{T_i}
C
\left(
a_{i,t}^{\pi}
\right)
\le B.
\end{aligned}
\label{eq:budget_constrained_objective}
\end{equation}
This objective captures the platform's goal of maximizing cumulative revenue under a hard budget constraint.

\section{Methodology}

In this section, we introduce the Uplift-Aware Decision Transformer
(UADT) framework for budget-constrained sequential incentive allocation.
As illustrated in Fig.~\ref{fig:uadt_framework}, UADT consists of four main components: (1) Sequential Causal Uplift (SCU) Modeling;
(2) Uplift-to-Go Construction; (3) Uplift-Aware Policy Learning;
and (4) Budget-Constrained Policy Inference. We next describe each
component in detail.

\subsection{Sequential Causal Uplift Model Construction}

Observed revenue conflates users' inherent value with the incremental contribution of marketing interventions and therefore cannot be directly used to construct uplift-to-go. Moreover, observational logs contain only the factual revenues under selectively assigned historical actions, while the potential revenues under alternative actions remain unobserved. To address these issues, we develop the Sequential Causal Uplift (SCU) model to jointly estimate action-specific potential revenues and historical action propensities.

Since user responses often depend on historical incentives, revenues, and costs, we employ a decoder-only Transformer with causal self-attention~\cite{chen2021decision}, referred to as the Causal Transformer (CT), to model sequential dependencies in historical interactions. For decision step \(t\), the CT encodes the step-wise input sequence \(o_{i,1:t}\) as \((g_{i,1},\ldots,g_{i,t})=F_{\phi}^{\mathrm{SCU}}(o_{i,1:t})\), where \(g_{i,t}\) denotes the historical representation at the current decision step. The causal self-attention mask ensures each position can access only the current and preceding inputs. Based on \(g_{i,t}\), the outcome head estimates the potential revenue as \(\hat{\mu}_{i,t}(a)=\mathrm{MLP}_{\mu}(g_{i,t},a)\), while the propensity head estimates the historical action probability as \(\hat e_{i,t}(a)=\mathrm{softmax}_{a}(\mathrm{MLP}_{e}(g_{i,t}))\), for \(a\in\mathcal{A}\).

Since the observational data provide only the revenue \(y_{i,t}\) corresponding to the factual action \(a_{i,t}\), the outcome and propensity heads are supervised by \(\mathcal{L}_{\mathrm{out}}=(y_{i,t}-\hat{\mu}_{i,t}(a_{i,t}))^2\) and \(\mathcal{L}_{\mathrm{prop}}=-\log \hat e_{i,t}(a_{i,t})\), respectively. The training objective of the SCU model is:
\begin{equation}
\mathcal{L}_{\mathrm{SCU}}
=
\mathcal{L}_{\mathrm{out}}
+
\beta\mathcal{L}_{\mathrm{prop}},
\end{equation}
where \(\beta\) is a hyperparameter that controls the strength of the propensity loss. More details of SCU model see Appendix.

\subsection{Uplift-to-Go Construction}

Traditional return-to-go in Decision Transformer accumulates observed rewards as the long-term conditioning signal~\cite{chen2021decision}. However, observed revenue is jointly determined by users' inherent value and the effects of marketing interventions, which leads sequential policies to favor naturally high-value users. To make the conditioning signal more accurately reflect the long-term incremental contribution of marketing actions, we construct uplift-to-go (UTG) relative to the no-intervention baseline.

For each decision step in an observational trajectory, we first define the available revenue under action \(a\) as:
\begin{equation}
\widetilde{Y}_{i,t}(a)
=
\begin{cases}
y_{i,t}, & a=a_{i,t},\\
\widehat{\mu}_{i,t}(a), & a\neq a_{i,t}.
\end{cases}
\end{equation}

When \(a\) is the factual action recorded in the trajectory, the observed revenue is used. For the remaining unobserved actions, the corresponding potential revenues are estimated by the outcome head of the SCU model. Based on this definition, the single-step uplift of the factual action at decision step \(t\) is \(\widetilde{r}^{\mathrm{up}}_{i,t}=\widetilde{Y}_{i,t}(a_{i,t})-\widetilde{Y}_{i,t}(0)\), where \(\widetilde{Y}_{i,t}(0)\) denotes the revenue under no intervention and is used to remove the influence of users' inherent value from the observed revenue.

We then accumulate the single-step uplift from the current time step to the end of the user trajectory to obtain UTG:
\begin{equation}
\mathrm{UTG}_{i,t}
=
\sum_{\tau=t}^{T_i}
\widetilde{r}^{\mathrm{up}}_{i,\tau}.
\end{equation}

Accordingly, the UTG values at adjacent steps satisfy the recursive relation \(\mathrm{UTG}_{i,t+1}=\mathrm{UTG}_{i,t}-\widetilde{r}^{\mathrm{up}}_{i,t}\). The resulting \(\mathrm{UTG}_{i,t}\) represents the long-term cumulative incremental revenue from decision step \(t\) onward and replaces the observed return-to-go in the conventional DT as the conditioning signal for sequential policy learning.

\subsection{Uplift-Aware Policy Learning}

To incorporate long-term incremental value conditions into sequential action decision-making, UADT adopts the Decision Transformer~\cite{chen2021decision} as its policy backbone to directly learn a sequential decision policy under budget constraints. For each decision step \(s\) in the sequence, the feature encoder maps the step-wise input \(o_{i,s}\) into a feature representation \(z_{i,s}=E_{\theta_E}(o_{i,s})\), where \(s=1,\ldots,t\) indexes the sequence positions up to the current decision step \(t\).

The step-wise feature representation, uplift-to-go, and cost-control parameter are then concatenated to form the fused representation \(u_{i,s}=z_{i,s}\oplus\mathrm{UTG}_{i,s}\oplus\lambda_c\), where \(\oplus\) denotes vector concatenation. To model temporal dependencies in the conditioned sequence, we use a Causal Transformer to generate sequential representations \((h_{i,1},\ldots,h_{i,t})=F_{\theta_P}(u_{i,1:t})\) for autoregressive action decision-making, where \(h_{i,t}\) denotes the sequential representation at the current decision position. Based on \(h_{i,t}\), the action policy head outputs a probability distribution over candidate actions:
\begin{equation}
\pi_{\theta}
\left(
a
\mid
u_{i,1:t}
\right)
=
\operatorname{softmax}_{a}
\left(
\operatorname{MLP}_{\theta_{\pi}}(h_{i,t})
\right),
\qquad
a\in\mathcal{A},
\end{equation}
where \(\theta=\{\theta_E,\theta_P,\theta_{\pi}\}\) denotes policy model parameters.

\noindent\textbf{Action Prediction Loss.}
The action prediction loss supervises the policy using the factual action \(a_{i,t}\) in the observational trajectory:
\begin{equation}
\mathcal L_{\mathrm{act}}
=
-
\log
\pi_{\theta}
\left(
a_{i,t}
\mid
u_{i,1:t}
\right).
\end{equation}
This loss enables the policy to learn sequential behavior patterns from observational trajectories while preventing it from deviating excessively from the historical action distribution.

% \noindent\textbf{Doubly Robust Uplift Loss.}
% Action prediction on observational trajectories may cause the policy to inherit selection bias from historical incentive allocation. We therefore introduce a doubly robust uplift loss, which uses the SCU model to estimate action-specific potential revenues and mitigates outcome-model estimation errors using factual residuals.

\noindent\textbf{Doubly Robust Uplift Loss.}
Action prediction on observational trajectories may inherit selection bias from the historical policy. Drawing on the doubly robust estimation principle~\cite{dudik2011doubly}, we design a doubly robust uplift loss for sequential marketing, combining potential revenues estimated by the SCU model with factual residuals to mitigate estimation errors.

For the factual action \(a_{i,t}\), the stabilized importance weight between the current and historical policies is defined as:
\begin{equation}
\rho_{i,t}^{\pi}
=
\operatorname{clip}
\left(
\frac{
\pi_{\theta}
\left(
a_{i,t}
\mid
u_{i,1:t}
\right)
}{
\max\left(
\widehat e_{i,t}(a_{i,t}),
\varepsilon
\right)
},
0,
M
\right).
\end{equation}
Here, \(\varepsilon\) prevents numerical instability caused by near-zero propensity scores, while \(M\) limits excessively large importance weights. Their specific values see Appendix.

The doubly robust revenue estimate under the current policy is:
\begin{equation}
\begin{aligned}
\widehat V_{i,t}^{\mathrm{DR}}(\pi_{\theta})
&=
\sum_{a\in\mathcal A}
\pi_{\theta}
\left(
a
\mid
u_{i,1:t}
\right)
\widehat\mu_{i,t}(a)
\\
&\quad+
\rho_{i,t}^{\pi}
\left[
y_{i,t}
-
\widehat\mu_{i,t}(a_{i,t})
\right].
\end{aligned}
\end{equation}

The doubly robust revenue estimate under the no-intervention baseline is:
\begin{equation}
\widehat V_{i,t}^{\mathrm{DR}}(0)
=
\widehat\mu_{i,t}(0)
+
\frac{
\mathbf 1[a_{i,t}=0]
}{
\widehat e_{i,t}(0)
}
\left[
y_{i,t}
-
\widehat\mu_{i,t}(0)
\right].
\end{equation}
For numerical stability, the inverse-propensity factor in the no-intervention estimator is implemented using the same propensity floor \(\varepsilon\) and clipping threshold \(M\) as above.

The doubly robust uplift of the current policy relative to the no-intervention baseline is:
\begin{equation}
\widehat r_{i,t}^{\mathrm{DR\text{-}up}}(\pi_{\theta})
=
\widehat V_{i,t}^{\mathrm{DR}}(\pi_{\theta})
-
\widehat V_{i,t}^{\mathrm{DR}}(0).
\end{equation}

The corresponding doubly robust uplift loss is defined as:
\begin{equation}
\mathcal L_{\mathrm{DR}}
=
-
\widehat r_{i,t}^{\mathrm{DR\text{-}up}}(\pi_{\theta}).
\end{equation}
This loss encourages the policy to select actions with larger single-step incremental contributions relative to the no-intervention baseline while alleviating historical allocation bias in observational data.

\noindent\textbf{Cost-Aware Policy Loss.}
While improving incremental revenue, the policy must also control the cost of marketing incentives. Based on the current action distribution, the expected single-step cost is defined as:
\begin{equation}
\mathcal L_{\mathrm{cost}}
=
\sum_{a\in\mathcal A}
\pi_{\theta}
\left(
a
\mid
u_{i,1:t}
\right)
C(a),
\end{equation}
where \(C(a)\) denotes the incentive cost of action \(a\).

The cost-aware policy optimization objective is:
\begin{equation}
\mathcal L_{\mathrm{DR\text{-}cost}}
=
\mathcal L_{\mathrm{DR}}
+
\lambda_c
\mathcal L_{\mathrm{cost}},
\end{equation}
where \(\lambda_c\) controls the cost sensitivity of the policy. A larger \(\lambda_c\) encourages low-cost or no-intervention actions, while a smaller \(\lambda_c\) allows more marketing interventions. During training, we sample different \(\lambda_c\) values for trajectories so that a single policy model can adapt to different budget levels. More details are provided in Appendix.

\noindent\textbf{Critic Guidance Loss.}
To mitigate the tendency of conditional action prediction to imitate actions with low long-term incremental value in historical trajectories, we design an uplift-to-go critic model inspired by CGDT~\cite{wang2024critic} to provide long-term incremental value supervision.

Given the user historical context \(H_{i,t}\) and any candidate action \(a\), the critic predicts the conditional mean \(\mu_{\psi}^{C}(H_{i,t},a)\) and uncertainty \(\sigma_{\psi}^{C}(H_{i,t},a)\) of the corresponding UTG distribution. The critic is first pretrained using the factual action \(a_{i,t}\) and its corresponding \(\mathrm{UTG}_{i,t}\) in the observational trajectory, with the Gaussian negative log-likelihood (NLL) loss:
\begin{equation}
\mathcal L_{C}
=
\frac{
\left[
\mathrm{UTG}_{i,t}
-
\mu_{\psi}^{C}(H_{i,t},a_{i,t})
\right]^2
}{
2
\left[
\sigma_{\psi}^{C}(H_{i,t},a_{i,t})
\right]^2
}
+
\log
\sigma_{\psi}^{C}(H_{i,t},a_{i,t}).
\end{equation}
After pretraining, the critic parameters \(\psi\) are fixed during policy learning. More details of critic training see Appendix.

For any candidate action \(a\), let \(\ell_{i,t}^{C}(a)\) denote the long-term value matching loss obtained by substituting the action into the above NLL. The critic guidance loss is defined as:
\begin{equation}
\mathcal L_{\mathrm{guide}}
=
\sum_{a\in\mathcal A}
\pi_{\theta}
\left(
a
\mid
u_{i,1:t}
\right)
\ell_{i,t}^{C}(a).
\end{equation}
Minimizing this loss increases the policy probability assigned to actions whose UTG distributions better match the target UTG, allowing the policy to remain within the action distribution supported by observational data while suppressing blind imitation of factual actions that obtain incidentally high UTG but have limited long-term incremental value.

\noindent\textbf{Overall Training Objective.}
The overall loss of UADT combines action prediction, doubly robust uplift optimization, cost control, and critic-based long-term value guidance:
\begin{equation}
\mathcal L_{\mathrm{UADT}}
=
\mathcal L_{\mathrm{act}}
+
\alpha
\left(
\mathcal L_{\mathrm{DR}}
+
\lambda_c
\mathcal L_{\mathrm{cost}}
\right)
+
\gamma
\mathcal L_{\mathrm{guide}}.
\end{equation}
% Here, \(\alpha\) and \(\gamma\) are hyperparameters controlling the weights of the doubly robust cost-aware objective and the critic guidance objective, respectively.
Here, \(\alpha\) weights the combined objective for doubly robust uplift optimization and cost-aware policy learning, while \(\gamma\) weights the critic guidance loss.

\subsection{Budget-Constrained Policy Inference}

At inference time, the platform first specifies the total budget \(B\). Since future uplift is unavailable, the target UTG cannot be directly observed. UADT therefore initializes the target condition as \(\mathrm{UTG}^{\mathrm{tar}}_{i,1}=G_0\), where \(G_0\) is determined by a selected quantile of the UTG distribution in the training data. The details of quantile selection are provided in Appendix.

For each decision step \(s\), the target-conditioned input is constructed as \(u_{i,s}^{\mathrm{tar}}=z_{i,s}\oplus\mathrm{UTG}_{i,s}^{\mathrm{tar}}\oplus\lambda_c\). For each candidate \(\lambda_c\), UADT performs sequential policy evaluation in chronological order and selects the current action as:
\begin{equation}
a_{i,t}^{\pi}
=
\arg\max_{a\in\mathcal A}
\pi_{\theta}
\left(
a
\mid
u_{i,1:t}^{\mathrm{tar}}
\right).
\end{equation}

After action selection, the SCU model estimates the single-step uplift as \(\widehat r_{i,t}^{\mathrm{up}}=\widehat\mu_{i,t}(a_{i,t}^{\pi})-\widehat\mu_{i,t}(0)\), and recursively updates the target UTG as \(\mathrm{UTG}_{i,t+1}^{\mathrm{tar}}=\mathrm{UTG}_{i,t}^{\mathrm{tar}}-\widehat r_{i,t}^{\mathrm{up}}\).

To determine the cost-control parameter \(\lambda_c\), we adopt a coarse-to-fine grid search over \([0,1]\). For each candidate \(\lambda_c\), UADT estimates the total revenue \(\widehat R(\lambda_c)\) and computes the total cost \(C(\lambda_c)\) of the resulting policy. It then selects the parameter with the highest estimated revenue under the budget constraint:
\begin{equation}
\lambda_c^*
=
\arg\max_{\lambda_c\in[0,1]}
\widehat R(\lambda_c),
\qquad
\mathrm{s.t.}
\quad
C(\lambda_c)\le B.
\end{equation}
The detailed inference pseudocode and coarse-to-fine grid search procedure are provided in Appendix.

\begin{figure*}[t]
    \centering
    \includegraphics[width=\textwidth]{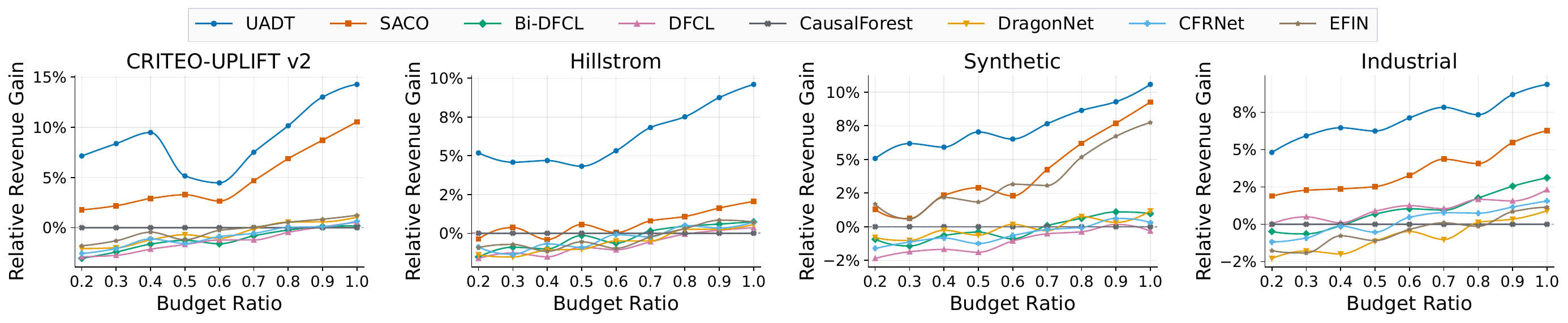}
    \caption{
    Relative Revenue Gain across budget ratios on four datasets.
    Causal Forest is used as the reference method within each dataset.
    UADT consistently achieves higher gains across low-, medium-, and high-budget levels.
    }
    \label{fig:overall_budget}
\end{figure*}

\begin{table*}[t]
\centering
\begingroup
\small
\setlength{\tabcolsep}{1.0mm}
\renewcommand{\arraystretch}{1.08}
\begin{tabular}{@{}c!{\vrule width 0.4pt}ccc!{\vrule width 0.4pt}ccc!{\vrule width 0.4pt}ccc!{\vrule width 0.4pt}ccc@{}}
\toprule
\multirow{2}{*}{Methods}
& \multicolumn{3}{c!{\vrule width 0.4pt}}{CRITEO-UPLIFT v2}
& \multicolumn{3}{c!{\vrule width 0.4pt}}{Hillstrom}
& \multicolumn{3}{c!{\vrule width 0.4pt}}{Synthetic}
& \multicolumn{3}{c@{}}{Industrial} \\
\cmidrule(lr){2-4}
\cmidrule(lr){5-7}
\cmidrule(lr){8-10}
\cmidrule(l){11-13}
& Rel. Rev. & ROI & BARate
& Rel. Rev. & ROI & BARate
& Rel. Rev. & ROI & BARate
& Rel. Rev. & ROI & BARate \\
\midrule
\textbf{UADT}
& \textbf{9.55\%} & \textbf{1.1595} & \textbf{0.9937}
& \textbf{6.97\%} & \textbf{1.1848} & 0.9914
& \textbf{8.06\%} & \textbf{1.1908} & 0.9946
& \textbf{7.59\%} & \textbf{1.1806} & \textbf{0.9991} \\
\midrule
Causal Forest
& 0.00\% & 1.0956 & 0.9602
& 0.00\% & 1.1152 & 0.9897
& 0.00\% & 1.1146 & 0.9829
& 0.00\% & 1.1033 & \underline{0.9989} \\
T-Learner
& -1.79\% & 1.0734 & 0.9498
& -1.10\% & 1.0875 & \underline{0.9980}
& -1.69\% & 1.0909 & 0.9746
& -0.82\% & 1.0912 & 0.9984 \\
DR-Learner
& -0.11\% & 1.1083 & 0.9404
& -0.31\% & 1.1018 & 0.9883
& -0.17\% & 1.1280 & 0.9571
& -1.16\% & 1.0861 & 0.9986 \\
TARNet
& -1.36\% & 1.0846 & 0.9452
& -0.70\% & 1.1224 & 0.9747
& -1.27\% & 1.1054 & 0.9699
& -0.10\% & 1.0983 & 0.9986 \\
CFRNet
& -0.51\% & 1.1012 & 0.9412
& -0.03\% & 1.1320 & 0.9696
& -0.27\% & 1.1113 & 0.9682
& 0.56\% & 1.1058 & 0.9984 \\
DragonNet
& -0.15\% & 1.1049 & 0.9408
& -0.26\% & 1.1122 & 0.9818
& 0.18\% & 1.1175 & 0.9728
& -0.42\% & 1.0943 & 0.9985 \\
EFIN
& 0.10\% & 1.1113 & 0.9396
& -0.05\% & \underline{1.1354} & 0.9688
& 4.42\% & 1.1351 & \textbf{0.9979}
& -0.06\% & 1.0980 & \underline{0.9989} \\
\midrule
DFCL
& -0.87\% & 1.0936 & 0.9429
& -0.44\% & 1.1064 & 0.9860
& -0.79\% & 1.0995 & 0.9711
& 1.30\% & 1.1146 & 0.9988 \\
Bi-DFCL
& -0.79\% & 1.0982 & 0.9416
& 0.04\% & 1.1170 & 0.9813
& 0.14\% & 1.1226 & 0.9640
& 1.46\% & 1.1139 & 0.9986 \\
\midrule
SACO
& \underline{5.89\%} & \underline{1.1168} & \underline{0.9865}
& \underline{0.93\%} & 1.1308 & 0.9737
& \underline{5.15\%} & \underline{1.1385} & \underline{0.9974}
& \underline{4.15\%} & \underline{1.1429} & 0.9985 \\
CMDP-25
& -1.12\% & 1.0878 & 0.9447
& -0.76\% & 1.0947 & 0.9927
& -1.32\% & 1.0841 & 0.9768
& 0.14\% & 1.1014 & 0.9985 \\
CMDP-50
& -1.64\% & 1.0761 & 0.9494
& -1.15\% & 1.0779 & 0.9975
& -1.68\% & 1.0732 & 0.9821
& -0.47\% & 1.0939 & 0.9988 \\
CMDP-75
& -2.21\% & 1.0647 & 0.9542
& -1.53\% & 1.0625 & \textbf{0.9981}
& -2.34\% & 1.0608 & 0.9885
& -1.71\% & 1.0801 & 0.9988 \\
\bottomrule
\end{tabular}
\endgroup
\caption{Overall performance averaged over nine budget ratios. All results are reported as the mean of five runs. Rel. Rev. denotes relative revenue gain against Causal Forest. The best result is indicated in bold, and the second-best result is underlined.}
\label{tab:overall_results}
\end{table*}

\section{Experiments}

\subsection{Experimental Setup}

\noindent\textbf{Datasets.}
In this section, we evaluate UADT on four datasets, including two public  datasets, one synthetic dataset, and one real industrial dataset. Brief descriptions are provided below, with further details in Appendix.
\begin{itemize}
    \item \textbf{CRITEO-UPLIFT v2.}
    This dataset is a large-scale uplift dataset with about 13.9 million samples collected from a Randomized Controlled Trial (RCT) \cite{diemert2018large}. Each sample contains 12 user features, a binary treatment indicator, and two response labels.
    
    % , i.e., ``visit'' and ``conversion''. Following the setting of DHCL, we use ``treatment'' as the action, ``conversion'' as the revenue label, and ``visit'' as the cost signal.

    \item \textbf{Hillstrom.}
    This dataset is collected from a randomized email marketing experiment \cite{hillstrom2008minethatdata}. It contains 64,000 user samples, 18 user features, three marketing groups, and several marketing response labels. 
    
    % We use user features as states, ``segment'' as the intervention action, and ``spend'' as the revenue signal. For budget consumption, we adopt a standardized email contact cost, where the no-intervention action has zero cost and each email intervention consumes one unit of budget.

    \item \textbf{Synthetic Dataset.}
    Following the data generation procedure in~\cite{yan2023end}, we construct a synthetic dataset with 10,000 simulated users. Each user has 30 interaction records, and each record contains 12 user features. The action space consists of four treatment actions.
    
    % The action space consists of four treatment actions. Revenues, costs, and state transitions are generated by a predefined data generation mechanism.

    \item \textbf{Industrial Dataset.}
    This dataset is collected from a real-world online financial credit payment platform and covers one week of payment and marketing interaction records. We use 1,224-dimensional user features, and the action space contains four marketing actions.
\end{itemize}

\begin{table*}[t]
\centering
\begingroup
\small
\setlength{\tabcolsep}{1.0mm}
\renewcommand{\arraystretch}{1.08}
\begin{tabular}{@{}l!{\vrule width 0.4pt}cc!{\vrule width 0.4pt}cc!{\vrule width 0.4pt}cc!{\vrule width 0.4pt}cc@{}}
\toprule
\multirow{2}{*}{\makebox[1.35cm][c]{Variant}}
& \multicolumn{2}{c!{\vrule width 0.4pt}}{CRITEO-UPLIFT v2}
& \multicolumn{2}{c!{\vrule width 0.4pt}}{Hillstrom}
& \multicolumn{2}{c!{\vrule width 0.4pt}}{Synthetic}
& \multicolumn{2}{c}{Industrial} \\
\cmidrule(lr){2-3} \cmidrule(lr){4-5} \cmidrule(lr){6-7} \cmidrule(l){8-9}
& Rel. Rev. & ROI
& Rel. Rev. & ROI
& Rel. Rev. & ROI
& Rel. Rev. & ROI \\
\midrule
\textbf{Full UADT}
& \textbf{0.00\%} & \textbf{1.1595}
& \textbf{0.00\%} & \textbf{1.1848}
& \textbf{0.00\%} & \textbf{1.1908}
& \textbf{0.00\%} & \textbf{1.1806} \\
w/o DR Loss
& -4.83\% & 1.1143
& -5.52\% & 1.1297
& -6.67\% & 1.1232
& -5.88\% & 1.1219 \\
w/o Cost Loss
& -3.48\% & 1.1402
& -4.14\% & 1.1564
& -5.22\% & 1.1496
& -4.01\% & 1.1543 \\
w/o Guidance Loss
& -1.60\% & 1.1430
& -1.43\% & 1.1699
& -2.38\% & 1.1652
& -1.87\% & 1.1612 \\
SCU-only
& -7.06\% & 1.0874
& -8.72\% & 1.0913
& -10.16\% & 1.0803
& -8.56\% & 1.0899 \\
\bottomrule
\end{tabular}
\endgroup
\caption{Ablation study of UADT averaged over nine budget ratios. Rel. Rev. denotes relative revenue change against Full UADT within the same dataset. All results are reported as the mean of five runs.}
\label{tab:ablation}
\end{table*}

\noindent\textbf{Baselines.}
We compare UADT with three categories of baseline methods: 
(1) Uplift Modeling Methods, including Causal Forest \cite{wager2018estimation}, T-Learner \cite{kunzel2019metalearners}, DR-Learner \cite{kennedy2023towards}, TARNet and CFRNet \cite{shalit2017estimating}, DragonNet \cite{shi2019adapting}, and EFIN \cite{liu2023explicit}, which allocate incentives according to estimated uplift scores; 
(2) Decision-Focused Causal Methods, including DFCL \cite{zhou2024decision} and Bi-DFCL \cite{zhang2026bi}, which combine causal effect estimation with downstream allocation objectives; 
and (3) Budget-Constrained Sequential Decision Methods, including SACO \cite{kong2026saco} and CMDP-25/50/75 \cite{xiao2019model}, which learn sequential allocation policies under budget constraints. See Appendix for more baseline details.

\noindent\textbf{Evaluation Metrics.}
\begin{itemize}
    \item \textbf{Revenue.}
    Given a policy \(\pi\), the action selected for user \(i\) at decision step \(t\) is denoted as \(a_{i,t}^{\pi}\). The total revenue on the test set is defined as \(R(\pi)=\sum_{i=1}^{N}\sum_{t=1}^{T_i}Y_{i,t}(a_{i,t}^{\pi})\). It measures the overall business gain achieved by the policy.

    \item \textbf{Relative Revenue Gain (Rel. Rev.).}
    Since the revenue scale differs across datasets, we report relative revenue gain to compare methods on a normalized scale. Given the revenue \(R(\pi)\) of a policy and the reference revenue \(R_{\mathrm{ref}}\), Rel. Rev. is defined as \(\mathrm{RelRev}(\pi)=(R(\pi)-R_{\mathrm{ref}})/R_{\mathrm{ref}}\). The reference method used in each experiment is specified in the corresponding table caption.

    \item \textbf{Return on Investment (ROI).}
    The total cost of policy \(\pi\) is defined as \(C(\pi)=\sum_{i=1}^{N}\sum_{t=1}^{T_i}C(a_{i,t}^{\pi})\). ROI is defined as \(\mathrm{ROI}(\pi)=R(\pi)/C(\pi)\). It measures revenue per unit cost and reflects resource allocation efficiency.

    \item \textbf{Budget Allocation Rate (BARate).}
    Given the total budget \(B\), BARate is defined as \(\mathrm{BARate}(\pi)=C(\pi)/B\), where \(C(\pi)\) is the total cost incurred by policy \(\pi\). It measures budget utilization under the given constraint.
\end{itemize}

\noindent\textbf{Implementation Details.}
For CRITEO-UPLIFT v2 and Hillstrom, we construct OBS training data following Bi-DFCL \cite{zhang2026bi} and split the data into 5\%, 75\%, 10\%, and 10\% for training the logging policy simulator, constructing OBS data, validation, and testing, respectively. The validation and test sets retain the original randomized assignments. For the Synthetic and Industrial datasets, we use an 8:1:1 split for training, validation, and testing. Records are grouped by user ID or relatively stable user features and ordered chronologically or by generation order to form sequential trajectories. Baseline hyperparameters follow the original papers, while UADT hyperparameters are selected on the validation set using Revenue as the criterion. Additional implementation details are provided in Appendix.

\subsection{Overall Performance}

Fig.~\ref{fig:overall_budget} shows the Relative Revenue Gain of different methods under low-budget ratios (0.2/0.3/0.4), medium-budget ratios (0.5/0.6/0.7), and high-budget ratios (0.8/0.9/1.0). UADT consistently outperforms the three categories of baselines across four datasets and different budget ranges, indicating that it can more reliably select effective decision actions under different budget levels. Traditional uplift modeling methods mainly rely on single-step uplift estimation and cannot fully exploit historical interactions. Decision-focused causal methods consider downstream allocation objectives but still lack long-term sequential modeling. Budget-constrained sequential decision methods can model trajectories, but their observed return conditioning may conflate users' inherent value with intervention-induced gains. In contrast, UADT can better distinguish high-uplift users from naturally high-value users and allocate budgets to actions with larger incremental contributions. Tab.~\ref{tab:overall_results} further reports the average Rel. Rev., ROI, and BARate over nine budget ratios. UADT achieves the best Rel. Rev. and ROI across all datasets while maintaining high budget utilization.

% \subsection{Ablation Study}

% Table~\ref{tab:ablation} reports the ablation results of UADT on four datasets. 
% We compare Full UADT with four variants: 
% (1) \textit{w/o DR Loss} denotes removing the Doubly Robust Uplift loss; 
% (2) \textit{w/o Cost Loss} denotes removing the cost loss; 
% (3) \textit{w/o Critic Loss} denotes removing the Uplift-to-Go Critic loss; 
% (4) \textit{Stage1-only} denotes using only the first-stage estimated uplift scores for ranking-based intervention action selection. 
% The results show that removing any key component leads to performance degradation, validating the contribution of each component to the overall performance of UADT.

% Specifically, Stage1-only suffers the largest performance drop. This indicates that first-stage uplift scores alone are insufficient for multi-round decisions, where sequential modeling is necessary. Removing DR Loss also leads to a clear performance drop, suggesting that doubly robust uplift estimation helps the model identify high-uplift users and provides more reliable incremental-value optimization signals. Removing Cost Loss also degrades performance, indicating that cost information should be incorporated into policy learning to guide an effective trade-off between revenue and cost. Without Critic Loss, the model lacks long-term incremental-value supervision and is more likely to favor actions with high short-term returns but limited long-term contribution, which hurts decision quality.

\subsection{Ablation Study}

Tab.~\ref{tab:ablation} reports the ablation results of UADT on four datasets.
We compare Full UADT with four variants:
(1) \textit{w/o DR Loss} denotes removing the doubly robust uplift loss \(\mathcal L_{\mathrm{DR}}\);
(2) \textit{w/o Cost Loss} denotes removing the cost-aware loss \(\mathcal L_{\mathrm{cost}}\);
(3) \textit{w/o Guidance Loss} denotes removing the critic guidance loss \(\mathcal L_{\mathrm{guide}}\);
and (4) \textit{SCU-only} denotes using only the single-step uplift scores estimated by the SCU model for ranking-based action allocation.
The results show that removing any key component leads to performance degradation, validating the contribution of each component to UADT.

Specifically, SCU-only suffers the largest performance drop. This indicates that single-step uplift scores estimated by the SCU model are insufficient for multi-round decisions, highlighting the importance of sequential policy learning. Removing DR Loss also leads to a clear performance drop, suggesting that the doubly robust objective helps alleviate historical allocation bias and provides reliable incremental-value optimization signals. Removing Cost Loss also degrades performance, indicating that cost-aware optimization is necessary to balance revenue and cost. Without Guidance Loss, the policy lacks long-term incremental-value supervision and becomes more susceptible to imitating factual actions with noisy or fortuitously high UTG values.

\subsection{Parameter Sensitivity}

\begin{figure}[t]
    \centering
    \includegraphics[width=\columnwidth]{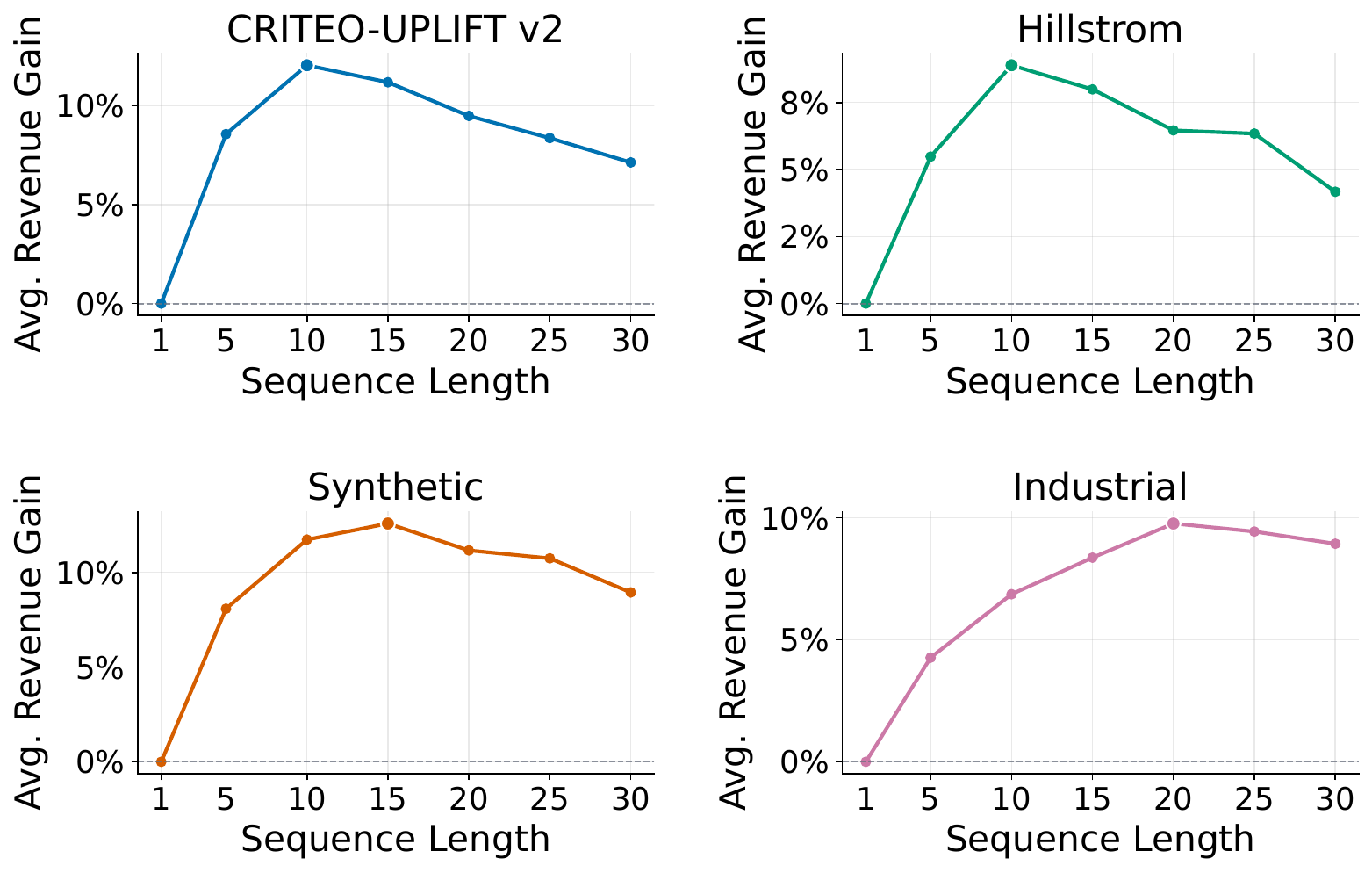}
    \caption{Parameter sensitivity analysis.}
    \label{fig:seq_len_sensitivity}
\end{figure}

Fig.~\ref{fig:seq_len_sensitivity} shows the effect of sequence length \(L\) on UADT, where \(L=1\) degenerates the model into a single-step decision setting without using cross-step historical interactions. As \(L\) increases from 1 to a medium range, the average Revenue Gain improves across the four datasets, indicating that historical behaviors and past intervention trajectories provide useful context for current decision action selection.

When the sequence length exceeds a suitable range, performance gains diminish or slightly decline. CRITEO-UPLIFT v2 and Hillstrom perform best around \(L=10\), while the Synthetic and Industrial datasets perform best at \(L=15\) and \(L=20\), respectively. This suggests that the effective historical window varies across scenarios. Short sequences are insufficient to capture historical dependencies, while overly long sequences may introduce historical noise weakly related to the current decision. Overall, a medium-length sequence window achieves a better trade-off between the utilization of historical information and noise control.

\section{Conclusion}
In this paper, we study the problem of budget-constrained sequential marketing incentive allocation and propose UADT. The framework estimates action-specific potential revenues and historical action propensities through a sequential causal uplift model and constructs uplift-to-go to guide policy learning with long-term incremental value rather than observed returns. Based on this design, UADT combines multiple training objectives with long-term value guidance to learn a sequential decision policy. Experiments on public, synthetic, and real-world industrial datasets demonstrate that UADT achieves higher average revenue than state-of-the-art baselines across budget levels. By explicitly modeling long-term incremental value and incorporating it into budget-constrained sequential decision-making, this work establishes a new paradigm for sequential causal policy learning.

\bibliography{aaai2027}

\clearpage
\appendix

\input{Appendix.tex}

\end{document}

%% file: Appendix.tex
\appendix

\setcounter{secnumdepth}{2}   % 确保 section/subsection 被编号

\section{Sequential Causal Uplift Model}
\label{app:scu}

The SCU encoder \(F_{\phi}^{\mathrm{SCU}}\) consists of an input embedding layer and a Causal Transformer. For the step-wise input \(o_{i,s}\) of user \(i\) at decision position \(s\), the user features, previous action, revenue, cost, and current decision position are encoded separately and projected into a unified hidden space:
\begin{equation}
\begin{aligned}
\operatorname{Emb}(o_{i,s})
=
W_{\mathrm{in}}\big[
& E_x(x_i)\oplus E_a(a_{i,s-1}) \\
& {}\oplus E_y(y_{i,s-1})
\oplus E_c(c_{i,s-1}) \\
& {}\oplus E_s(s)
\big]+b_{\mathrm{in}},
\end{aligned}
\end{equation}
where \(\oplus\) denotes vector concatenation; \(E_x(\cdot)\), \(E_y(\cdot)\), and \(E_c(\cdot)\) denote the feature mappings for user features, revenue, and cost, respectively; \(E_a(\cdot)\) denotes the action embedding; and \(E_s(\cdot)\) denotes the decision-position embedding. The static user features \(x_i\) are shared across all decision positions of user \(i\).

The embedded step-wise input sequence is then processed by the Causal Transformer:
\begin{equation}
\begin{aligned}
(g_{i,1},\ldots,g_{i,t})
&=
F_{\phi}^{\mathrm{SCU}}(o_{i,1:t}) \\
&=
\operatorname{CT}_{\phi}
\left(
\operatorname{Emb}(o_{i,1}),
\ldots,
\operatorname{Emb}(o_{i,t})
\right),
\end{aligned}
\end{equation}
where \(g_{i,t}\) denotes the historical representation at the current decision position and is used as the input to the outcome and propensity heads. A causal attention mask ensures that position \(s\) can access only the inputs from positions \(1\) to \(s\), thereby preventing information leakage from future interactions.

At the first decision step, where no historical interaction is available, unified start placeholders are used for the historical action, revenue, and cost to construct the initial step-wise input.

Based on the historical representation \(g_{i,t}\), the outcome head estimates the potential revenues under different candidate actions, while the propensity head estimates the probabilities that the historical policy selects each action. The entire SCU model, including its encoder and two prediction heads, is trained separately from the subsequent policy model using the outcome and propensity losses defined in the main text.

After training, the parameters of the SCU encoder, outcome head, and propensity head are frozen and are not jointly optimized with the policy model. The frozen SCU model is used to estimate action-specific potential revenues and historical action propensities, supporting UTG construction, doubly robust uplift optimization, and policy inference. The factual revenue prediction and historical action propensity prediction performance of SCU is further evaluated in Appendix~\ref{app:scu_evaluation}.

\section{Doubly Robust Uplift Loss}
\label{app:dr}

To ensure the numerical stability of doubly robust estimation, we set the propensity floor to \(\varepsilon=10^{-6}\) and the upper clipping threshold for importance weights to \(M=10\) in all experiments. The same stabilization settings are applied to the inverse-propensity weights of both the current policy and the no-intervention baseline.

\section{Cost-Aware Policy Learning}
\label{app:cost_aware}

During policy training, we randomly sample a cost-control parameter for each trajectory from a continuous uniform distribution over \([0,1]\):
\begin{equation}
\lambda_c \sim \operatorname{Uniform}(0,1).
\end{equation}
All decision steps within the same trajectory share the same \(\lambda_c\), ensuring a consistent revenue-cost preference throughout the trajectory. Different trajectories may be assigned different values, and \(\lambda_c\) is resampled for the same trajectory across training epochs. Through this conditional training scheme, a single policy model can learn different trade-offs between incremental revenue and intervention cost and adapt to different cost constraints.

A smaller \(\lambda_c\) places greater emphasis on improving incremental revenue, whereas a larger \(\lambda_c\) strengthens the cost penalty and encourages the policy to select lower-cost or no-intervention actions.

\section{Critic Model}
\label{app:critic}

The UTG critic model is pretrained separately before policy learning. For each decision step in an observational trajectory, the critic takes the user historical context \(H_{i,t}\) and factual action \(a_{i,t}\) as input, with the corresponding \(\mathrm{UTG}_{i,t}\) serving as the supervision signal. The cost-control parameter \(\lambda_c\) is not included in the critic input, allowing the critic to model the long-term incremental-value distribution conditioned only on the historical context and action.

Given \(H_{i,t}\) and \(a_{i,t}\), the critic predicts the conditional mean \(\mu_{\psi}^{C}(H_{i,t},a_{i,t})\) and uncertainty \(\sigma_{\psi}^{C}(H_{i,t},a_{i,t})\) of the UTG distribution. It is optimized using the Gaussian negative log-likelihood loss defined in the main text:
\begin{equation}
\mathcal L_{C}
=
\frac{
\left[
\mathrm{UTG}_{i,t}
-
\mu_{\psi}^{C}(H_{i,t},a_{i,t})
\right]^2
}{
2
\left[
\sigma_{\psi}^{C}(H_{i,t},a_{i,t})
\right]^2
}
+
\log
\sigma_{\psi}^{C}(H_{i,t},a_{i,t}).
\end{equation}
This objective enables the critic to estimate both the conditional mean and uncertainty of long-term incremental value under different historical contexts and actions. After pretraining, all critic parameters \(\psi\) are frozen and are not jointly updated with the policy model.

During policy learning, for each candidate action \(a\), the frozen critic evaluates its conditional UTG distribution under the same user historical context. Substituting the candidate action and target \(\mathrm{UTG}_{i,t}\) into the above negative log-likelihood yields the long-term value matching loss:
\begin{equation}
\ell_{i,t}^{C}(a)
=
\frac{
\left[
\mathrm{UTG}_{i,t}
-
\mu_{\psi}^{C}(H_{i,t},a)
\right]^2
}{
2
\left[
\sigma_{\psi}^{C}(H_{i,t},a)
\right]^2
}
+
\log
\sigma_{\psi}^{C}(H_{i,t},a).
\end{equation}
These candidate-specific losses are used to construct the critic guidance loss defined in the main text. During policy optimization, gradients are propagated only to the policy parameters \(\theta\), while the frozen critic provides consistent long-term incremental-value guidance for candidate actions.

\section{Target UTG Initialization}
\label{app:utg_initialization}

Since future uplift is unavailable during inference, an initial target UTG must be specified for each user trajectory. We first construct the empirical distribution of the initial UTG values from the training trajectories:
\begin{equation}
\mathcal G_{\mathrm{train}}
=
\left\{
\mathrm{UTG}_{i,1}
\mid
i\in\mathcal U_{\mathrm{train}}
\right\}.
\end{equation}
The largest initial UTG in the training data defines the upper bound of the target UTG:
\begin{equation}
G_{\max}
=
\max_{i\in\mathcal U_{\mathrm{train}}}
\mathrm{UTG}_{i,1}.
\end{equation}

Given a UTG quantile hyperparameter \(q\), the initial target value is set to the \(q\)-th quantile of the empirical initial-UTG distribution:
\begin{equation}
G_0
=
Q_q
\left(
\mathcal G_{\mathrm{train}}
\right),
\end{equation}
where \(Q_q(\cdot)\) denotes the empirical quantile function. The highest quantile satisfies:
\begin{equation}
Q_1
\left(
\mathcal G_{\mathrm{train}}
\right)
=
G_{\max}.
\end{equation}
The target UTG of each test trajectory is initialized as:
\begin{equation}
\mathrm{UTG}_{i,1}^{\mathrm{tar}}
=
G_0.
\end{equation}
A higher quantile specifies a more aggressive long-term incremental-value target, whereas a lower quantile provides a more conservative target condition. The quantile \(q\) is treated as a dataset-specific hyperparameter and selected according to validation performance. The quantile adopted for each dataset and the corresponding sensitivity results are reported in the additional experimental results (Appendix~\ref{app:utg_sensitivity}).

\section{Budget-Constrained Policy Inference}
\label{app:inference}

\noindent\textbf{Budget Construction.}
For each dataset, we determine the maximum total budget according to the total number of candidate decision steps in the test set and the highest single-step incentive cost. The maximum action cost is defined as:
\begin{equation}
C_{\max}
=
\max_{a\in\mathcal A}
C(a).
\end{equation}
The total number of candidate decision steps in the test set is defined as:
\begin{equation}
N_{\mathrm{dec}}
=
\sum_{i\in\mathcal U_{\mathrm{test}}}
T_i.
\end{equation}
Accordingly, the maximum total budget is defined as:
\begin{equation}
B_{\max}
=
N_{\mathrm{dec}}C_{\max}.
\end{equation}
This value corresponds to the theoretical total cost incurred when the highest-cost action is selected at every candidate decision step. Given a budget ratio \(r_B\), the actual total budget is defined as:
\begin{equation}
B
=
r_BB_{\max}.
\end{equation}
We consider nine budget ratios:
\begin{equation}
r_B
\in
\{0.2,0.3,0.4,0.5,0.6,0.7,0.8,0.9,1.0\}.
\end{equation}
The ratios \(0.2\), \(0.3\), and \(0.4\) represent low-budget levels; \(0.5\), \(0.6\), and \(0.7\) represent medium-budget levels; and \(0.8\), \(0.9\), and \(1.0\) represent high-budget levels.

\noindent\textbf{Cross-Fitted Potential Revenue Estimation.}
To estimate the total revenue of different candidate policies on the test set, we separately train SCU models for policy evaluation and apply five-fold cross-fitting to obtain potential revenue estimates for all test users, decision steps, and candidate actions.

Specifically, the test users are partitioned into five mutually disjoint subsets:
\begin{equation}
\mathcal U_{\mathrm{test}}
=
\bigcup_{k=1}^{5}
\mathcal U^{(k)}.
\end{equation}
These subsets satisfy:
\begin{equation}
\mathcal U^{(k)}
\cap
\mathcal U^{(l)}
=
\varnothing,
\qquad
k\neq l.
\end{equation}
For the \(k\)-th subset, an SCU model is trained using the remaining four subsets and is then used to predict the potential revenues of users in the held-out subset. Let \(\phi^{(-k)}\) denote the SCU parameters learned without using the \(k\)-th subset. For each \(i\in\mathcal U^{(k)}\), the potential revenue under action \(a\) is estimated as:
\begin{equation}
\widehat\mu_{i,t}(a)
=
\widehat\mu_{\phi^{(-k)}}
\left(
H_{i,t},a
\right),
\qquad
a\in\mathcal A.
\end{equation}
This procedure is repeated five times until every test user has been held out once. Therefore, the potential revenues of each test user are estimated by an SCU model that is not trained using that user's trajectory. Cross-fitting is performed at the user level, such that all decision steps belonging to the same user remain in the same subset.

To maintain consistency with the notation in the main text, we continue to use \(\widehat\mu_{i,t}(a)\) to denote potential revenue estimates. During inference and policy evaluation, this notation specifically refers to the out-of-fold predictions generated by the five-fold cross-fitted SCU models. After cross-fitting, the SCU model parameters are frozen.

For the action \(a_{i,t}^{\pi}(\lambda_c)\) selected by the candidate policy, the available revenue is defined as:
\begin{equation}
\widetilde Y_{i,t}
\left(
a_{i,t}^{\pi}(\lambda_c)
\right)
=
\begin{cases}
y_{i,t},
&
a_{i,t}^{\pi}(\lambda_c)=a_{i,t},
\\[4pt]
\widehat\mu_{i,t}
\left(
a_{i,t}^{\pi}(\lambda_c)
\right),
&
a_{i,t}^{\pi}(\lambda_c)\neq a_{i,t}.
\end{cases}
\end{equation}
When the policy action matches the factual action in the test trajectory, the observed revenue \(y_{i,t}\) is used. Otherwise, the corresponding potential revenue predicted by the cross-fitted SCU model is used.

The estimated total revenue of the policy conditioned on \(\lambda_c\) is defined as:
\begin{equation}
\widehat R(\lambda_c)
=
\sum_{i\in\mathcal U_{\mathrm{test}}}
\sum_{t=1}^{T_i}
\widetilde Y_{i,t}
\left(
a_{i,t}^{\pi}(\lambda_c)
\right).
\end{equation}
Its total cost is defined as:
\begin{equation}
C(\lambda_c)
=
\sum_{i\in\mathcal U_{\mathrm{test}}}
\sum_{t=1}^{T_i}
C
\left(
a_{i,t}^{\pi}(\lambda_c)
\right).
\end{equation}
The same cross-fitted potential revenue estimates are used for all candidate values of \(\lambda_c\), ensuring a consistent policy search procedure.

\noindent\textbf{Sequential Policy Inference.}
For each candidate cost-control parameter \(\lambda_c\), UADT performs policy inference over the test trajectories in chronological order. The target UTG of each trajectory is first initialized using the selected \(G_0\). At each decision step, the policy selects the following action:
\begin{equation}
a_{i,t}^{\pi}
=
\arg\max_{a\in\mathcal A}
\pi_{\theta}
\left(
a
\mid
u_{i,1:t}^{\mathrm{tar}}
\right).
\end{equation}
When the selected action matches the factual action, the observed revenue is used for offline revenue evaluation; otherwise, the corresponding potential revenue estimated by the cross-fitted SCU model is used. The resulting revenue and action cost are accumulated to obtain the estimated total revenue and total cost of the candidate policy.

After action selection, the SCU model estimates the single-step uplift relative to no intervention as:
\begin{equation}
\widehat r_{i,t}^{\mathrm{up}}
=
\widehat\mu_{i,t}
\left(
a_{i,t}^{\pi}
\right)
-
\widehat\mu_{i,t}(0).
\end{equation}
The target UTG is then recursively updated as:
\begin{equation}
\mathrm{UTG}_{i,t+1}^{\mathrm{tar}}
=
\mathrm{UTG}_{i,t}^{\mathrm{tar}}
-
\widehat r_{i,t}^{\mathrm{up}}.
\end{equation}
Here, \(\widetilde Y_{i,t}\) is used to evaluate the total revenue of the candidate policy, whereas \(\widehat r_{i,t}^{\mathrm{up}}\) is used to update the target UTG. The former uses the observed revenue when the selected and factual actions match, while the latter is consistently computed from the SCU potential revenue estimates to support recursive inference.

The complete sequential inference procedure for a given \(\lambda_c\) is summarized in Algorithm~\ref{alg:sequential_inference}.

\begin{algorithm}[t]
\caption{Sequential Policy Inference for a Given \(\lambda_c\)}
\label{alg:sequential_inference}
\begin{algorithmic}[1]
\REQUIRE Test trajectories \(\mathcal D_{\mathrm{test}}\); trained policy \(\pi_{\theta}\); cross-fitted potential revenue estimates \(\widehat\mu\); initial target UTG \(G_0\); candidate parameter \(\lambda_c\); action cost function \(C(\cdot)\)
\ENSURE Policy actions \(\{a_{i,t}^{\pi}(\lambda_c)\}\), estimated total revenue \(\widehat R(\lambda_c)\), and total cost \(C(\lambda_c)\)
\STATE Initialize \(\widehat R(\lambda_c)\leftarrow 0\) and \(C(\lambda_c)\leftarrow 0\)
\FOR{each test user \(i\)}
    \STATE Initialize \(\mathrm{UTG}_{i,1}^{\mathrm{tar}}\leftarrow G_0\)
    \FOR{\(t=1,\ldots,T_i\)}
        \STATE Construct the target-conditioned sequence \(u_{i,1:t}^{\mathrm{tar}}\)
        \STATE Select:
        \[
        a_{i,t}^{\pi}
        \leftarrow
        \arg\max_{a\in\mathcal A}
        \pi_{\theta}
        \left(
        a
        \mid
        u_{i,1:t}^{\mathrm{tar}}
        \right)
        \]
        \STATE Record \(a_{i,t}^{\pi}\)
        \IF{\(a_{i,t}^{\pi}=a_{i,t}\)}
            \STATE \(\widetilde Y_{i,t}\leftarrow y_{i,t}\)
        \ELSE
            \STATE \(\widetilde Y_{i,t}\leftarrow
            \widehat\mu_{i,t}(a_{i,t}^{\pi})\)
        \ENDIF
        \STATE \(\widehat R(\lambda_c)
        \leftarrow
        \widehat R(\lambda_c)+\widetilde Y_{i,t}\)
        \STATE \(C(\lambda_c)
        \leftarrow
        C(\lambda_c)+C(a_{i,t}^{\pi})\)
        \STATE \(\widehat r_{i,t}^{\mathrm{up}}
        \leftarrow
        \widehat\mu_{i,t}(a_{i,t}^{\pi})
        -
        \widehat\mu_{i,t}(0)\)
        \STATE \(\mathrm{UTG}_{i,t+1}^{\mathrm{tar}}
        \leftarrow
        \mathrm{UTG}_{i,t}^{\mathrm{tar}}
        -
        \widehat r_{i,t}^{\mathrm{up}}\)
    \ENDFOR
\ENDFOR
\RETURN \(\{a_{i,t}^{\pi}(\lambda_c)\}\),
\(\widehat R(\lambda_c)\), and \(C(\lambda_c)\)
\end{algorithmic}
\end{algorithm}

\noindent\textbf{Coarse-to-Fine Grid Search.}
We perform a coarse-to-fine grid search over \([0,1]\) to determine the cost-control parameter satisfying the given budget. The coarse-search step size is set to \(0.1\), producing the following candidate set:
\begin{equation}
\Lambda_{\mathrm{coarse}}
=
\{0,0.1,0.2,\ldots,1.0\}.
\end{equation}
For each coarse candidate \(\lambda_c\), Algorithm~\ref{alg:sequential_inference} is executed to obtain its estimated total revenue and total cost. Among the candidates satisfying the budget constraint, we select:
\begin{equation}
\bar\lambda_c
=
\arg\max_{\lambda_c\in\Lambda_{\mathrm{coarse}}}
\widehat R(\lambda_c),
\qquad
\mathrm{s.t.}
\quad
C(\lambda_c)\le B.
\end{equation}

A fine-grained search is then performed within a local interval of radius \(0.1\) around \(\bar\lambda_c\), with the interval restricted to \([0,1]\). Its lower and upper bounds are defined as:
\begin{equation}
\lambda_{\mathrm{low}}
=
\max
\left(
0,\bar\lambda_c-0.1
\right),
\end{equation}
and:
\begin{equation}
\lambda_{\mathrm{high}}
=
\min
\left(
1,\bar\lambda_c+0.1
\right),
\end{equation}
respectively. The fine-search step size is set to \(0.02\), producing the following candidate set:
\begin{equation}
\Lambda_{\mathrm{fine}}
=
\{
\lambda_{\mathrm{low}},
\lambda_{\mathrm{low}}+0.02,
\lambda_{\mathrm{low}}+0.04,
\ldots,
\lambda_{\mathrm{high}}
\}.
\end{equation}
For example, when \(\bar\lambda_c=0.5\), the fine-search interval is \([0.4,0.6]\), and the candidate set is:
\begin{equation}
\{0.40,0.42,0.44,\ldots,0.58,0.60\}.
\end{equation}

The final cost-control parameter is selected as:
\begin{equation}
\lambda_c^*
=
\arg\max_{\lambda_c\in\Lambda_{\mathrm{fine}}}
\widehat R(\lambda_c),
\qquad
\mathrm{s.t.}
\quad
C(\lambda_c)\le B.
\end{equation}
The corresponding policy actions, estimated total revenue, and total cost are used as the final inference results under the given budget. The complete search procedure is summarized in Algorithm~\ref{alg:grid_search}.

\begin{algorithm}[t]
\caption{Budget-Constrained Coarse-to-Fine Grid Search}
\label{alg:grid_search}
\begin{algorithmic}[1]
\REQUIRE Total budget \(B\); test trajectories \(\mathcal D_{\mathrm{test}}\); trained policy \(\pi_{\theta}\); cross-fitted potential revenue estimates \(\widehat\mu\); initial target UTG \(G_0\)
\ENSURE Optimal parameter \(\lambda_c^*\); final policy actions \(\{a_{i,t}^{\pi}(\lambda_c^*)\}\); estimated revenue \(\widehat R(\lambda_c^*)\); total cost \(C(\lambda_c^*)\)
\STATE Construct:
\[
\Lambda_{\mathrm{coarse}}
\leftarrow
\{0,0.1,0.2,\ldots,1.0\}
\]
\STATE Initialize the feasible coarse-search set:
\[
\mathcal S_{\mathrm{coarse}}
\leftarrow
\varnothing
\]

\FOR{each \(\lambda_c\in\Lambda_{\mathrm{coarse}}\)}
    \STATE Run Algorithm~\ref{alg:sequential_inference} to obtain
    \(\{a_{i,t}^{\pi}(\lambda_c)\}\),
    \(\widehat R(\lambda_c)\), and \(C(\lambda_c)\)
    \IF{\(C(\lambda_c)\le B\)}
        \STATE Add the result to
        \(\mathcal S_{\mathrm{coarse}}\)
    \ENDIF
\ENDFOR

\STATE Select the parameter \(\bar\lambda_c\) with the highest estimated revenue from \(\mathcal S_{\mathrm{coarse}}\)
\STATE Set:
\[
\lambda_{\mathrm{low}}
\leftarrow
\max(0,\bar\lambda_c-0.1)
\]
\STATE Set:
\[
\lambda_{\mathrm{high}}
\leftarrow
\min(1,\bar\lambda_c+0.1)
\]
\STATE Construct \(\Lambda_{\mathrm{fine}}\) over
\([\lambda_{\mathrm{low}},\lambda_{\mathrm{high}}]\)
with step size \(0.02\)
\STATE Initialize the feasible fine-search set:
\[
\mathcal S_{\mathrm{fine}}
\leftarrow
\varnothing
\]

\FOR{each \(\lambda_c\in\Lambda_{\mathrm{fine}}\)}
    \STATE Run Algorithm~\ref{alg:sequential_inference} to obtain
    \(\{a_{i,t}^{\pi}(\lambda_c)\}\),
    \(\widehat R(\lambda_c)\), and \(C(\lambda_c)\)
    \IF{\(C(\lambda_c)\le B\)}
        \STATE Add the result to
        \(\mathcal S_{\mathrm{fine}}\)
    \ENDIF
\ENDFOR

\STATE Select the parameter \(\lambda_c^*\) with the highest estimated revenue from \(\mathcal S_{\mathrm{fine}}\)
\RETURN \(\lambda_c^*\),
\(\{a_{i,t}^{\pi}(\lambda_c^*)\}\),
\(\widehat R(\lambda_c^*)\), and \(C(\lambda_c^*)\)
\end{algorithmic}
\end{algorithm}

\section{Dataset Details}
\label{app:datasets}

We evaluate UADT on two public datasets, one synthetic dataset, and one real-world industrial dataset. All methods are trained on observational data and selected and evaluated on independent RCT validation and test sets. At each decision step in the RCT data, only the revenue corresponding to the randomly assigned factual action is observed. Potential revenues under the remaining counterfactual actions are estimated by five-fold cross-fitted SCU models.

\noindent\textbf{CRITEO-UPLIFT v2.}
CRITEO-UPLIFT v2 is a large-scale public uplift dataset collected from a randomized controlled trial, containing approximately 13.9 million samples. Each sample contains 12 user features, a binary treatment indicator, and two response labels, namely \textit{visit} and \textit{conversion}.

We use the binary treatment indicator as the action, where action \(0\) denotes no intervention and action \(1\) denotes marketing intervention. The \textit{conversion} label is used as the revenue signal. The cost of the no-intervention action is set to zero, while the marketing intervention cost is specified by the predefined action cost function \(C(a)\).

The original data are divided into four mutually disjoint subsets. Specifically, \(5\%\) of the samples are used to train the logging policy simulator, \(75\%\) are used to construct the OBS training data, \(10\%\) form the validation set, and the remaining \(10\%\) form the test set. Following the observational data construction procedure of Bi-DFCL described in the main text, the logging policy simulator selectively assigns actions to samples in the OBS data pool, thereby introducing selection bias from historical action allocation. The validation and test sets retain the original randomized action assignments.

Since the original dataset consists of independent single-round samples, we group samples according to relatively stable user features and arrange them following the original record order to construct sequential trajectories. At each decision step, the model input contains only the current and preceding interaction information, preventing information leakage from future steps.

\noindent\textbf{Hillstrom.}
The Hillstrom dataset is collected from a randomized email marketing experiment and contains 64,000 user samples with 18 user features. It includes three randomly assigned marketing groups corresponding to no email intervention and two different email marketing interventions.

We use the \textit{segment} variable as the marketing action, where the no-email group corresponds to action \(0\), and the other two groups correspond to different email marketing actions. The subsequent customer spending amount, \textit{spend}, is used as the revenue signal. The no-intervention action incurs no marketing cost, while the costs of the two email interventions are specified by the corresponding action cost function.

The dataset is divided using the same \(5\%/75\%/10\%/10\%\) proportions for training the logging policy simulator, constructing the OBS training data, model validation, and final testing, respectively. The OBS training data are generated by a selective logging policy following the Bi-DFCL construction procedure described in the main text, whereas the validation and test sets retain the original randomized action assignments.

Since the original Hillstrom dataset also consists of single-round user samples, we group samples according to relatively stable user attributes and arrange them following the original record order to form sequential trajectories for modeling historical dependencies across decision steps.

\noindent\textbf{Synthetic Dataset.}
Following the data generation procedure described in the main text, we construct a synthetic sequential dataset containing 10,000 simulated users. Each user has 30 consecutive decision records, and each decision step contains 12-dimensional user features. The action space contains four discrete actions, where action \(0\) denotes no intervention and the remaining actions represent different types or intensities of marketing interventions.

User states, action-dependent revenues, action costs, and state transitions between adjacent decision steps are generated by a predefined data generation mechanism. The current action affects not only the revenue and cost at the current decision step but also the subsequent user state, producing multi-round interaction trajectories with long-term action effects and cross-step dependencies.

The data are partitioned by user into training, validation, and test sets with a ratio of \(8:1:1\). The training trajectories are generated by a selective logging policy and therefore constitute OBS training data. The validation and test trajectories use randomized action assignments and constitute RCT data.

At each decision step in the RCT validation and test sets, only the observed revenue under the randomly assigned factual action is retained; the potential revenues under the remaining candidate actions are neither generated nor stored. Therefore, when the action selected by the evaluated policy matches the factual action, the observed revenue is used directly. Otherwise, the potential revenue under the corresponding counterfactual action is estimated by the five-fold cross-fitted SCU models.

\noindent\textbf{Industrial Dataset.}
The industrial dataset is collected from a real-world online financial credit payment platform and covers one week of user payment behaviors and marketing interactions. Each decision step contains 1,224-dimensional user features. The action space consists of four discrete marketing actions, where action \(0\) denotes no intervention and the remaining actions correspond to different marketing incentive strategies.

The revenue signal is derived from user transaction revenue observed after each marketing decision. The cost of each marketing action is determined by its platform-configured incentive cost, while the no-intervention action incurs no marketing cost. User interaction records are grouped by user ID and ordered according to their actual occurrence time to form natural multi-round decision trajectories.

The data are partitioned by user into training, validation, and test sets with a ratio of \(8:1:1\). The training set consists of OBS trajectories generated by the platform's historical marketing policy and is used to train UADT and all baseline methods. The validation and test sets are collected from independent randomized marketing experiments and retain the randomized action assignments for hyperparameter selection and final policy evaluation. All interaction records belonging to the same user are assigned to the same data split to prevent user-level information leakage.

\noindent\textbf{Training and Evaluation Protocol.}
All four datasets use OBS data for model training and independent RCT data for model validation and final testing. For CRITEO-UPLIFT v2 and Hillstrom, the OBS training data are constructed from the original RCT data following the Bi-DFCL procedure described in the main text. For the Synthetic dataset, the OBS training trajectories are generated by a selective logging policy. For the Industrial dataset, the OBS training trajectories are collected from the platform's historical marketing policy.

For all four datasets, the RCT validation and test sets contain only the observed revenue under the randomly assigned factual action at each decision step and do not provide the true potential revenues under all candidate actions. When the action selected by an evaluated policy matches the factual action, the corresponding observed revenue is used directly. Otherwise, the potential revenue under the selected action is estimated by the five-fold cross-fitted SCU models. All methods are evaluated using the same out-of-fold potential revenue estimates, ensuring a consistent and fair comparison.

\section{Baseline Details}
\label{app:baselines}

We compare UADT with three categories of representative baseline methods, including uplift modeling methods, decision-focused causal learning methods, and budget-constrained sequential decision methods. All baselines use the same OBS training data, action space, revenue definition, and action costs as UADT, and are selected and evaluated on the same RCT validation and test sets.

For non-sequential methods, each decision step is treated as an independent marketing allocation instance. These methods estimate the incremental revenues of different actions based on the currently available user information and perform action allocation under the given total budget.

\subsection{Uplift Modeling Methods}

\begin{itemize}
    \item \textbf{Causal Forest.}
    Causal Forest employs an ensemble of causal trees to capture heterogeneous treatment effects across users and allocates marketing incentives according to the estimated individual uplift scores.

    \item \textbf{T-Learner.}
    For each intervention--control pair, T-Learner separately trains two independent outcome models on the intervention and control samples and estimates uplift as the difference between their predicted outcomes.

    \item \textbf{DR-Learner.}
    DR-Learner combines potential outcome models and propensity scores to construct doubly robust pseudo-outcomes and subsequently learns user-level conditional treatment effects.

    \item \textbf{TARNet.}
    TARNet employs a shared representation network to encode user features and uses action-specific outcome heads to estimate the potential revenues and corresponding uplift under different actions.

    \item \textbf{CFRNet.}
    CFRNet extends TARNet by introducing a representation balancing constraint across action groups to reduce counterfactual estimation bias caused by differences in their feature distributions.

    \item \textbf{DragonNet.}
    DragonNet jointly learns action-specific potential outcomes and historical action propensities from a shared user representation, using propensity prediction supervision to improve treatment effect estimation.

    \item \textbf{EFIN.}
    EFIN explicitly models the interactions between user features and marketing actions to estimate the incremental effects of different actions on user responses.
\end{itemize}

For the above uplift modeling methods, we calculate the predicted uplift of each intervention action relative to the no-intervention action and prioritize actions with larger positive incremental revenues. Final action allocation is performed under the given total budget constraint.

\subsection{Decision-Focused Causal Methods}

\begin{itemize}
    \item \textbf{DFCL.}
    DFCL jointly optimizes causal effect estimation and the downstream marketing allocation objective, making the learned uplift estimates more suitable for budget-constrained decision making.

    \item \textbf{Bi-DFCL.}
    Bi-DFCL further accounts for action selection bias in observational data and employs bidirectional decision-focused learning to improve the alignment between causal effect estimation and downstream allocation objectives.
\end{itemize}

For DFCL and Bi-DFCL, the estimated action-specific incremental revenues are used as decision scores, and marketing actions are allocated under the same action costs and total budget settings as UADT.

\subsection{Budget-Constrained Sequential Decision Methods}

\begin{itemize}
    \item \textbf{SACO.}
    SACO employs a Decision Transformer to model sequential interactions between users and the marketing platform and generates sequential incentive allocation decisions under a given total budget through cost-control parameter search.

    \item \textbf{CMDP.}
    CMDP formulates marketing incentive allocation as a cost-constrained Markov decision process and uses the cost-control parameter \(\lambda\) to balance revenue and intervention cost. Since the policy network must be retrained for different values of \(\lambda\), we construct three baseline variants, CMDP25, CMDP50, and CMDP75, by setting \(\lambda\) to \(0.25\), \(0.5\), and \(0.75\), respectively.
\end{itemize}

SACO and the CMDP variants directly model the multi-round marketing decision process. For a fair comparison, they use the same user states, historical actions, revenues, costs, and candidate actions as UADT, together with the same budget definition and test evaluation protocol.

\section{Implementation Details}
\label{app:implementation}

For the loss coefficients in SCU and UADT, we perform hyperparameter tuning separately on the validation set of each dataset and select the optimal configuration according to Revenue. Specifically, we set \(\beta=0.9\), \(\alpha=0.7\), and \(\gamma=0.3\) for CRITEO-UPLIFT v2; \(\beta=0.7\), \(\alpha=0.6\), and \(\gamma=0.2\) for Hillstrom; \(\beta=0.8\), \(\alpha=0.8\), and \(\gamma=0.5\) for Synthetic; and \(\beta=1.0\), \(\alpha=0.7\), and \(\gamma=0.4\) for Industrial.

Here, \(\beta\) controls the weight of the propensity prediction loss relative to the factual revenue prediction loss in SCU, \(\alpha\) controls the contribution of the doubly robust cost-aware objective in UADT, and \(\gamma\) controls the contribution of the UTG critic guidance loss. Since Hillstrom has a relatively small data scale, we assign a lower weight to the UTG critic guidance loss. Synthetic provides relatively sufficient supervision signals, and thus larger weights are assigned to the doubly robust cost-aware objective and the UTG critic model loss. Industrial contains high-dimensional user features and multiple intervention actions, so a larger weight is used for the propensity prediction loss.

\section{Additional Experimental Results}
\label{app:additional_results}

This section further evaluates the predictive performance of the two pretrained components in UADT and analyzes the effect of target UTG initialization on the final decision performance. Specifically, we first evaluate the ability of the SCU model to predict factual revenue and historical action propensities. We then evaluate the UTG critic model in predicting long-term cumulative incremental value. Finally, we investigate how different target UTG quantiles affect the average relative revenue gain.

\subsection{SCU Model Evaluation}
\label{app:scu_evaluation}

The SCU model contains an outcome head and a propensity head, which estimate action-specific potential revenues and historical action-selection propensities, respectively. After training, the SCU model is frozen and used for UTG construction, doubly robust uplift optimization, and subsequent policy inference.

Since each decision step in an observational trajectory contains only the factual revenue corresponding to the action selected by the historical policy, the true counterfactual revenues under the remaining actions are unobserved. Therefore, we evaluate the outcome head using the observed revenue under the factual action rather than directly measuring prediction errors over all potential outcomes.

We use Revenue RMSE and Propensity NLL to evaluate the SCU model.

\noindent\textbf{Revenue RMSE.}
Revenue RMSE measures the difference between the predicted revenue and the observed revenue under the factual action:
\begin{equation}
\operatorname{Revenue\ RMSE}
=
\sqrt{
\frac{1}{N_{\mathrm{step}}}
\sum_{i,t}
\left[
y_{i,t}
-
\widehat{\mu}_{i,t}(a_{i,t})
\right]^2
},
\end{equation}
where \(N_{\mathrm{step}}\) denotes the total number of decision steps in the evaluation set, \(y_{i,t}\) is the observed revenue under the factual action \(a_{i,t}\), and \(\widehat{\mu}_{i,t}(a_{i,t})\) is the corresponding revenue predicted by SCU. A lower Revenue RMSE indicates more accurate factual revenue prediction by the outcome head.

Since the revenue definitions and numerical scales differ across datasets, Revenue RMSE should primarily be interpreted within each dataset. Its absolute values should not be directly compared across datasets to determine their relative prediction difficulty.

\noindent\textbf{Propensity NLL.}
Propensity NLL measures the quality of the historical action-selection probabilities predicted by the propensity head:
\begin{equation}
\operatorname{Propensity\ NLL}
=
-
\frac{1}{N_{\mathrm{step}}}
\sum_{i,t}
\log
\left[
\max
\left(
\widehat{e}_{i,t}(a_{i,t}),
\varepsilon
\right)
\right],
\end{equation}
where \(\widehat{e}_{i,t}(a_{i,t})\) denotes the probability assigned by the propensity head to the factual action \(a_{i,t}\), and \(\varepsilon\) is a small constant that prevents numerical instability when the predicted probability approaches zero. A lower Propensity NLL indicates that the model assigns higher and more appropriate probabilities to the actions selected by the historical policy.

For datasets with different numbers of candidate actions, the absolute values of Propensity NLL should not be evaluated using the same criterion. If the model assigns an equal probability to every candidate action, the corresponding NLL is:
\begin{equation}
\operatorname{NLL}_{\mathrm{uniform}}
=
\log |\mathcal{A}|,
\end{equation}
where \(|\mathcal{A}|\) denotes the number of actions. Specifically, the uniform-prediction NLL values for two-, three-, and four-action settings are \(0.6931\), \(1.0986\), and \(1.3863\), respectively. Therefore, the same Propensity NLL may represent different predictive performance under different action spaces. For example, an NLL of \(0.7\) is close to uniform prediction in a binary-action setting, indicating limited predictive ability, but is clearly better than uniform prediction in three- or four-action settings.

Nevertheless, uniform-prediction NLL provides only an intuitive reference because the action distribution of the historical policy may be imbalanced. In practice, the results should also be interpreted according to the empirical action distribution of each dataset. We primarily compare the obtained Propensity NLL with the corresponding uniform-prediction level and examine its stability across different runs.

Propensity NLL is evaluated on independent held-out OBS trajectories because the propensity head aims to model the selective action-allocation mechanism of the historical policy rather than the randomized action assignment in the RCT data.

\begin{table*}[t]
\centering
\begin{tabular}{lcccc}
\toprule
Dataset
& Number of Actions
& Revenue RMSE \(\downarrow\)
& Propensity NLL \(\downarrow\)
& Uniform NLL \\
\midrule
CRITEO-UPLIFT v2
& 2
& \(0.0510 \pm 0.0004\)
& \(0.2864 \pm 0.0031\)
& 0.6931 \\
Hillstrom
& 3
& \(0.1236 \pm 0.0047\)
& \(0.6127 \pm 0.0092\)
& 1.0986 \\
Synthetic
& 4
& \(0.0879 \pm 0.0028\)
& \(0.5038 \pm 0.0061\)
& 1.3863 \\
Industrial
& 4
& \(0.1098 \pm 0.0035\)
& \(0.6841 \pm 0.0074\)
& 1.3863 \\
\bottomrule
\end{tabular}
\caption{Prediction performance of the SCU model. Results are reported as the mean and standard deviation over five runs. Lower values indicate better performance.}
\label{tab:scu_evaluation}
\end{table*}

Table~\ref{tab:scu_evaluation} shows that the SCU model achieves stable factual revenue prediction performance across all four datasets. The standard deviations of Revenue RMSE over five independent runs are small, indicating that the outcome head can consistently fit the observed revenue under factual actions.

CRITEO-UPLIFT v2 uses the binary conversion label as its revenue signal. Since this label is highly sparse, its Revenue RMSE is numerically small, but the value should not be directly compared with those on datasets using continuous revenue signals. Hillstrom uses continuous customer spending as the revenue signal, which exhibits relatively large variation and consequently produces a higher Revenue RMSE. The revenues and state transitions in Synthetic are generated by predefined mechanisms and follow relatively regular patterns, resulting in a lower prediction error.

For propensity prediction, the Propensity NLL values on all four datasets are substantially lower than their corresponding uniform-prediction levels. The Propensity NLL on CRITEO-UPLIFT v2 is \(0.2864\), which is clearly lower than the uniform-prediction NLL of \(0.6931\) for two actions. Hillstrom obtains an NLL of \(0.6127\), compared with \(1.0986\) for uniform prediction over three actions. Synthetic and Industrial both contain four actions and achieve Propensity NLL values of \(0.5038\) and \(0.6841\), respectively, both substantially lower than the corresponding uniform-prediction NLL of \(1.3863\).

Although Synthetic contains more actions than CRITEO-UPLIFT v2, it still achieves a relatively low Propensity NLL because its historical action-generation mechanism follows more explicit patterns. In contrast, the historical policy in Industrial is influenced by high-dimensional user features and complex business rules, making propensity prediction more challenging. Nevertheless, its result remains clearly better than uniform prediction.

Overall, the SCU model can reliably predict factual revenues and effectively capture the action-allocation mechanism of the historical policy, providing stable revenue and propensity estimates for subsequent UTG construction and doubly robust uplift optimization.

\subsection{UTG Critic Model Evaluation}
\label{app:critic_evaluation}

The UTG critic model predicts the conditional mean and uncertainty of the UTG distribution based on the user historical context and the current action. It is first pretrained independently on observational trajectories and then frozen to provide long-term incremental-value guidance for different candidate actions during policy optimization.

Since the primary role of the UTG critic model is to estimate long-term cumulative incremental value under a given historical context and action, we use UTG RMSE to evaluate the prediction performance of its conditional mean.

\noindent\textbf{UTG RMSE.}
UTG RMSE measures the difference between the conditional mean predicted by the UTG critic model and the UTG constructed from the corresponding trajectory:
\begin{equation}
\operatorname{UTG\ RMSE}
=
\sqrt{
\frac{1}{N_{\mathrm{step}}}
\sum_{i,t}
\left[
\operatorname{UTG}_{i,t}
-
\mu_{\psi}^{C}
\left(
H_{i,t},a_{i,t}
\right)
\right]^2
},
\end{equation}
where \(\operatorname{UTG}_{i,t}\) denotes the cumulative incremental revenue from decision step \(t\) to the end of the trajectory, and \(\mu_{\psi}^{C}(H_{i,t},a_{i,t})\) denotes the conditional UTG mean predicted by the UTG critic model based on historical context \(H_{i,t}\) and factual action \(a_{i,t}\). A lower UTG RMSE indicates more accurate prediction of long-term cumulative incremental value.

\begin{table}[t]
\centering
\begin{tabular}{lc}
\toprule
Dataset & UTG RMSE \(\downarrow\) \\
\midrule
CRITEO-UPLIFT v2 & \(0.1348 \pm 0.0031\) \\
Hillstrom        & \(0.1789 \pm 0.0068\) \\
Synthetic        & \(0.1206 \pm 0.0040\) \\
Industrial       & \(0.1627 \pm 0.0052\) \\
\bottomrule
\end{tabular}
\caption{Prediction performance of the UTG critic model. Results are reported as the mean and standard deviation over five runs. Lower values indicate better performance.}
\label{tab:critic_evaluation}
\end{table}

As shown in Table~\ref{tab:critic_evaluation}, the UTG critic model achieves stable UTG prediction performance across all four datasets. The small standard deviations over five independent runs indicate that the model can consistently estimate long-term cumulative incremental value under different historical contexts and actions.

Compared with single-step factual revenue, UTG accumulates multiple single-step uplift values from the current decision step to the end of the trajectory. It is therefore jointly affected by subsequent user states, historical interventions, and cross-step dependencies, making UTG prediction more difficult than single-step revenue prediction. Accordingly, the UTG RMSE values are generally higher than the Revenue RMSE values of SCU, which is consistent with the characteristics of long-term cumulative-value prediction.

Synthetic contains explicit state transitions and long-term action effects, and its sequence-generation mechanism is relatively stable. It therefore achieves the lowest UTG RMSE. Hillstrom has a relatively small data scale, and its customer spending exhibits substantial variation, resulting in a higher error in long-term cumulative incremental-value prediction. Industrial contains high-dimensional user features and complex real-world marketing interactions, making UTG prediction more difficult than on Synthetic, although the model still exhibits stable performance.

These results demonstrate that the pretrained UTG critic model can effectively capture the relationship among user history, current actions, and long-term cumulative incremental value, thereby providing reliable long-term value guidance for candidate actions during policy learning.

\subsection{Sensitivity Analysis of Target UTG Initialization}
\label{app:utg_sensitivity}

During inference, future uplift is unavailable, and an initial target UTG must therefore be specified for each test trajectory. We first construct the empirical distribution of initial UTG values from the training trajectories and use its \(q\)-th quantile as the initial target value \(G_0\). A higher quantile corresponds to a more aggressive long-term incremental-value target, whereas a lower quantile specifies a more conservative target.

We select the target UTG quantile from:
\begin{equation}
q
\in
\{0.5,0.6,0.7,0.8,0.9,1.0\}.
\end{equation}

For each candidate quantile, we perform the complete budget-constrained policy inference procedure under nine budget ratios:
\begin{equation}
r_B
\in
\{0.2,0.3,0.4,0.5,0.6,0.7,0.8,0.9,1.0\}.
\end{equation}
These ratios cover low-, medium-, and high-budget settings.

We evaluate each initialization quantile using the average relative revenue gain over the nine budget ratios:
\begin{equation}
\operatorname{Avg.\ Rel.\ Rev.}(q)
=
\frac{1}{9}
\sum_{r_B}
\operatorname{RelRev}(q,r_B),
\end{equation}
where \(\operatorname{RelRev}(q,r_B)\) denotes the relative revenue gain obtained using target quantile \(q\) under budget ratio \(r_B\).

\begin{table*}[t]
\centering
\begin{tabular}{ccccc}
\toprule
Target UTG Quantile \(q\)
& CRITEO-UPLIFT v2
& Hillstrom
& Synthetic
& Industrial \\
\midrule
0.5 & 7.08\% & 4.83\% & 5.87\% & 5.34\% \\
0.6 & 7.92\% & 5.66\% & 6.48\% & 6.09\% \\
0.7 & 8.67\% & 6.31\% & 7.13\% & 6.79\% \\
0.8 & 9.21\% & \textbf{6.97\%} & 7.72\% & \textbf{7.59\%} \\
0.9 & \textbf{9.55\%} & 6.55\% & \textbf{8.06\%} & 7.24\% \\
1.0 & 8.91\% & 5.92\% & 7.41\% & 6.68\% \\
\bottomrule
\end{tabular}
\caption{Average relative revenue gain under different target UTG initialization quantiles. The best result on each dataset is shown in bold.}
\label{tab:utg_sensitivity}
\end{table*}

Based on validation performance, we use \(q=0.9\) for CRITEO-UPLIFT v2 and Synthetic, and \(q=0.8\) for Hillstrom and Industrial. The corresponding average relative revenue gains are \(9.55\%\), \(6.97\%\), \(8.06\%\), and \(7.59\%\), respectively, consistent with the average UADT results reported in the main text.

As shown in Table~\ref{tab:utg_sensitivity}, the average relative revenue gain generally increases as the target UTG quantile rises from \(0.5\) to a medium-to-high level. This indicates that an excessively low initial target UTG is overly conservative and may cause the policy to select actions with limited long-term incremental contributions. Appropriately increasing the target UTG encourages the policy to select actions with larger long-term cumulative incremental value.

However, performance decreases on all four datasets when the target quantile is further increased to \(q=1.0\). This setting corresponds to the maximum initial UTG among the training trajectories, which is typically determined by a small number of trajectories with exceptionally high cumulative incremental revenue. Using this maximum value as the common target condition for all test trajectories may impose an excessively aggressive long-term value requirement that lies outside the range supported by most historical contexts and action combinations, thereby reducing the stability of conditional action prediction and budget-constrained inference.

The optimal target quantile also varies across datasets. CRITEO-UPLIFT v2 and Synthetic achieve their best performance at \(q=0.9\), whereas Hillstrom and Industrial perform best at \(q=0.8\). These results indicate that target UTG initialization should balance the pursuit of high long-term incremental value against the value range supported by historical data. Therefore, the target quantile should be selected separately according to validation performance rather than uniformly setting it to the maximum UTG for all datasets.